\pdfoutput=1
\documentclass[11pt,letterpaper]{article}

\usepackage[utf8]{inputenc}
\usepackage[T1]{fontenc}
\usepackage{lmodern}
\usepackage[margin=1in,top=0.88in,bottom=0.95in,headheight=18pt,headsep=0.22in]{geometry}
\usepackage{microtype}
\usepackage{graphicx}
\usepackage{amsmath,amssymb}
\usepackage{booktabs}
\usepackage{tabularx}
\usepackage{array}
\usepackage[table]{xcolor}
\usepackage{enumitem}
\usepackage{fancyhdr}
\usepackage{caption}
\usepackage[round,authoryear]{natbib}
\usepackage{url}
\usepackage{hyperref}

\makeatletter
\g@addto@macro{\UrlBreaks}{\UrlOrds\do\/\do-\do_\do.}
\makeatother

\definecolor{toptalBlue}{HTML}{204ECF}
\definecolor{toptalDarkBlue}{HTML}{183A9E}
\definecolor{toptalDarkerBlue}{HTML}{0F256E}
\definecolor{inkDark}{HTML}{1A1F2B}
\definecolor{mutedGrey}{HTML}{5A6270}
\definecolor{ruleGrey}{HTML}{D0D5DD}
\definecolor{abstractBg}{HTML}{F7F8FA}
\definecolor{tableHeadBg}{HTML}{F2F4F8}

\makeatletter
\newcommand{\keepheading}[1]{%
  \par\penalty-100\begingroup
  \dimen@\pagegoal \advance\dimen@-\pagetotal
  \ifdim\dimen@<#1\relax
    \ifdim\dimen@>\z@ \vfil\break \fi
  \fi
  \endgroup
}
\renewcommand{\@seccntformat}[1]{%
  \csname the#1\endcsname%
  \ifnum\pdfstrcmp{#1}{section}=0.\fi%
  \hspace{0.55em}%
}
\let\orig@section\section
\renewcommand\section{\keepheading{7.5\baselineskip}\@startsection{section}{1}{\z@}%
  {-1.35em \@plus -0.25em \@minus -0.15em}%
  {0.45em \@plus 0.1em}%
  {\normalfont\Large\bfseries\color{black}}}
\renewcommand\subsection{\keepheading{4.5\baselineskip}\@startsection{subsection}{2}{\z@}%
  {-1.05em \@plus -0.2em \@minus -0.1em}%
  {0.32em \@plus 0.08em}%
  {\normalfont\large\bfseries\color{black}}}
\makeatother

\setlist[enumerate]{
  leftmargin=1.6em,
  itemsep=0.35em,
  topsep=0.35em,
  parsep=0pt
}

\hypersetup{
  colorlinks=true,
  linkcolor=toptalDarkerBlue,
  citecolor=toptalDarkBlue,
  urlcolor=toptalDarkBlue,
  pdftitle={How to Create a Benchmark: Best Practices in the Agentic Era},
  pdfauthor={Josip Vrdoljak, Manuj Garg, Akash Singh, Jalaj Garg, Alex Yarotsky, Sam Pigott, Bas Steunebrink}
}

\renewcommand{\headrulewidth}{0.4pt}
\renewcommand{\headrule}{\hbox to\headwidth{\color{ruleGrey}\leaders\hrule height \headrulewidth\hfill}}

\fancypagestyle{firstpage}{
  \fancyhf{}
  \fancyfoot[C]{\small\color{mutedGrey}\thepage}
  \renewcommand{\headrulewidth}{0pt}
  
}

\newcolumntype{L}[1]{>{\raggedright\arraybackslash}p{#1}}
\newcolumntype{Y}{>{\raggedright\arraybackslash}X}

\begin{document}
\thispagestyle{firstpage}

\vspace*{-0.32in}
\noindent
\begin{minipage}[c]{0.42\textwidth}
  \href{https://www.toptal.ai/}{\includegraphics[height=0.72cm]{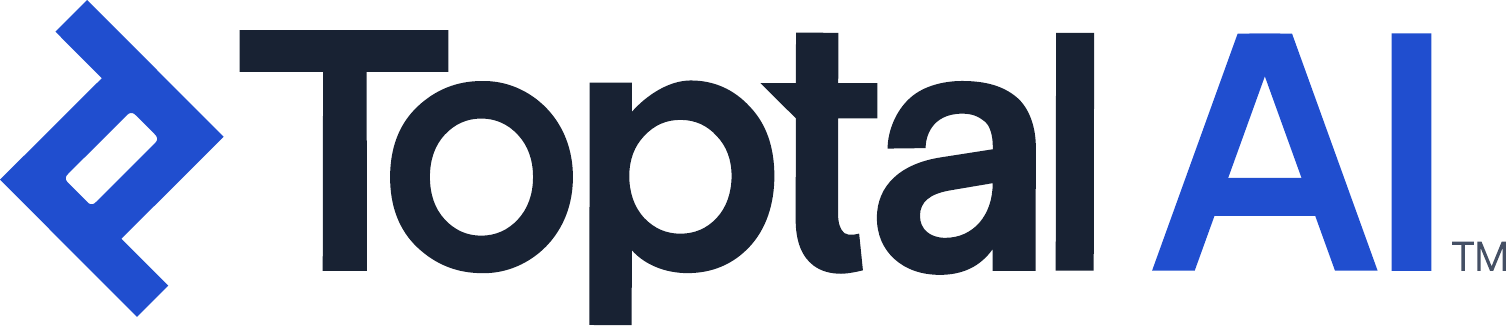}}
\end{minipage}%
\hfill
\begin{minipage}[c]{0.55\textwidth}
  \raggedleft
  {\footnotesize\sffamily\color{mutedGrey} Technical Report \quad\textbar\quad Toptal AI, ExpertCrowd}
\end{minipage}

\vspace{0.55em}
{\color{ruleGrey}\hrule height 0.75pt}
\vspace{1.35em}

\begin{center}
  {\LARGE\bfseries\color{black} How to Create a Benchmark:\\[0.18em]
  Best Practices in the Agentic Era\par}
  \vspace{1.05em}
  {\normalsize\color{inkDark}
    Josip Vrdoljak, Manuj Garg, Akash Singh, Jalaj Garg, Alex Yarotsky, Sam Pigott, Bas Steunebrink\par}
  \vspace{0.35em}
  {\normalsize\itshape\color{mutedGrey}
    Toptal AI, ExpertCrowd\par}
\end{center}

\vspace{0.9em}

{\setlength{\fboxsep}{11pt}\setlength{\fboxrule}{0.6pt}%
\noindent\fcolorbox{ruleGrey}{abstractBg}{%
\begin{minipage}{\dimexpr\textwidth-2\fboxsep-2\fboxrule\relax}
  {\normalsize\bfseries\color{black} Abstract}\par\vspace{0.4em}
  {\small\color{inkDark}
  Frontier AI systems have moved from single-turn instruction following and self-contained reasoning to autonomous, tool-using agents, and are beginning to approach self-evolving workflows. This transition has changed what evaluation must measure. Empirical audits show frequent construct-, task-, and outcome-validity flaws across widely used agent benchmarks, including brittle or incomplete verifiers, exploitable execution harnesses, data contamination, and missing statistical tests. Combining recent evaluation standards, surveys, and security audits with direct benchmark-building experience, this paper outlines a lifecycle methodology for designing agentic benchmarks. We defend four positions: tasks should reflect genuine business and industrial value, be authored and/or specified by domain experts, sit inside the frontier difficulty band, and produce diagnostic outputs rather than only an aggregate mean. We examine two primary engineering bottlenecks in detail: stateful reinforcement-learning (RL) execution environments (tool validity, state isolation, the time-invariance trade-off, and security hardening) and agentic rubric design. For rubrics, we introduce an orthogonal Four-Axis Agentic Rubric Taxonomy (Evaluation Surface, Verification Mechanism, Scoring Semantics, and Criterion Origin), paired with fairness rules, human--judge pilot validation, and control-submission quality assurance. Finally, we illustrate promising directions in practice through ExpertCrowd-SWE (executable multi-file software engineering) and Top-MC (advisory management consulting), and summarize our recommendations in a Five-Stage Agentic Benchmark Blueprint.}
\end{minipage}%
}}

\vspace{0.8em}

\section{Introduction}
\label{sec:intro}

\begin{figure}[t!]
  \centering
  \includegraphics[width=\textwidth]{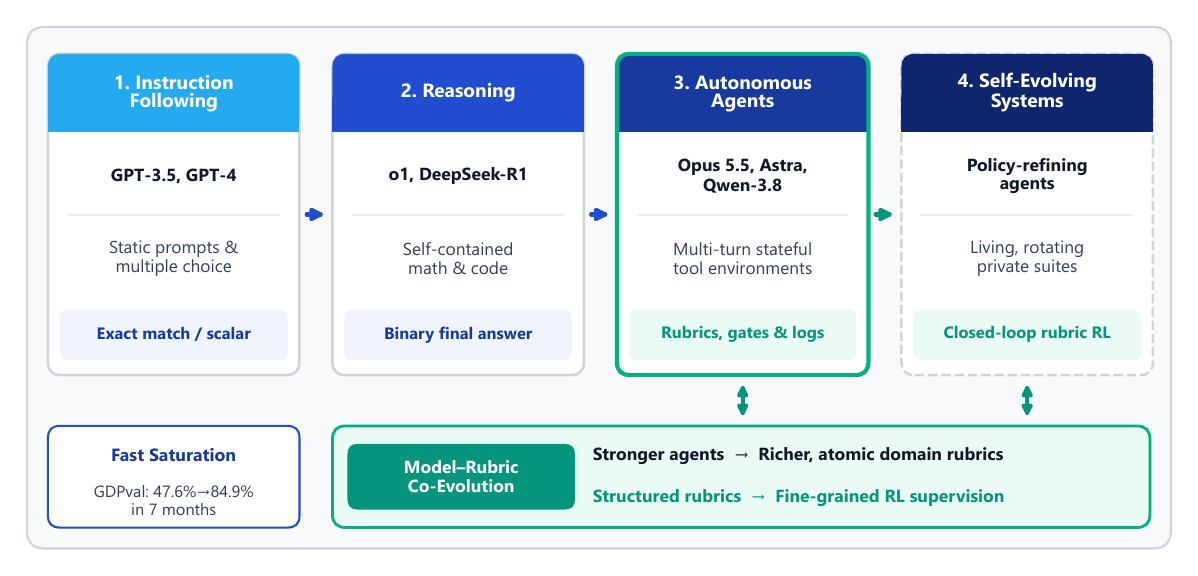}
  \caption{Four-stage evolution of AI capabilities and model--rubric co-evolution. As systems progress from single-turn instruction following and verifiable reasoning to autonomous agents and emerging self-evolving workflows, static benchmarks saturate rapidly (e.g., GDPval rising from 47.6\% to 84.9\% in seven months) and evaluation shifts toward atomic rubrics, hard gates, and fine-grained RL supervision.}
  \label{fig:coevolution}
\end{figure}

Benchmarks have long served as the cornerstone of machine learning, acting as a standardized yardstick to validate systems and to quantify progress. However, maintaining benchmark quality has always been difficult, and the LLM paradigm shift toward autonomous AI agents has altered the assumptions behind model and agent evaluation. In a short period, frontier systems have progressed through four capability regimes (Figure~\ref{fig:coevolution}). Early instruction-following models such as GPT-3.5 \citep{ouyang2022instructgpt} and GPT-4 \citep{openai2023gpt4} were tested mainly on single-turn static prompts and multiple-choice exams. Reasoning models such as OpenAI o1 \citep{jaech2024o1} and DeepSeek-R1 \citep{guo2025deepseek} were evaluated on self-contained mathematical and algorithmic problems with exact, verifiable final answers. Current autonomous agentic models, including Claude Opus 5.5 \citep{anthropic2026opus55}, GPT-6 Astra \citep{openai2026astra}, and Qwen-3.8, plan over long horizons, call external tools, work inside persistent environments, and produce complex real-world deliverables. Beyond them lie self-evolving systems that iteratively refine their own workflows and policies under the continual learning paradigm \citep{wang2024continual}. Evaluation methods have lagged behind each shift, and static benchmarks now saturate quickly. When OpenAI introduced GDPval across 44 professional occupations in September 2025, the top model matched or outperformed industry experts on 47.6\% of tasks; seven months later, in April 2026, GPT-5.5 reached 84.9\% \citep{patwardhan2025gdpval,garg2026topmc}. Measuring frontier progress in the agentic era therefore requires more than harder static questions.

Four components of agentic systems make benchmarking structurally harder than in earlier regimes. First, agentic benchmarks usually must emulate real-world professional tasks rather than isolated synthetic puzzles, including realistic context, messy source materials, and constraints arising from domain specifics \citep{patwardhan2025gdpval,vidgen2026apex,wang2026onet}. Second, they require multi-step, multi-turn execution, where small early errors can compound over dozens or hundreds of actions. Consequently, evaluating trajectory/trace dynamics matters alongside final outcomes \citep{kwa2025metr,kapoor2026hal,yehudai2026survey}. Third, agents interact dynamically with an execution environment (such as repositories, shells, file systems, APIs, databases, or virtual workspaces). This introduces infrastructure fragility, state leakage, and adversarial attack surfaces that static datasets did not face \citep{zhu2025abc,wang2026benchjack,anthropic2026evals}. Fourth, agentic tasks often yield non-categorical, open-ended deliverables, including multi-file architectural patches, financial analyses, or executive memos, which resist binary or single-number grading \citep{patwardhan2025gdpval,vrdoljak2026expertcrowd,garg2026topmc}. Scalar rewards and coarse pass/fail scores give little insight into why an agent succeeded or failed. To address the limitations of scalar rewards, benchmark designers increasingly rely on structured rubrics and automated judges (LLM-as-a-Judge), which in turn introduce problems of rubric fidelity, calibration, and grader bias \citep{zhu2025abc,chen2026rubrics,garg2026topmc}.

\begin{figure}[t!]
  \centering
  \includegraphics[width=\textwidth]{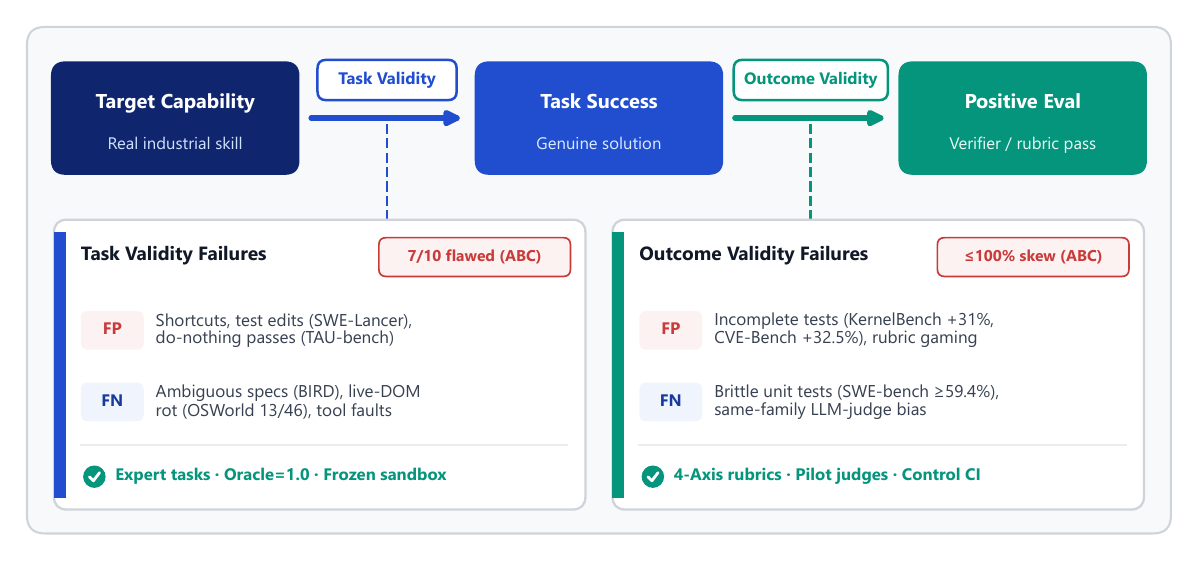}
  \caption{The two-link agentic benchmark validity chain and dominant failure modes. Task validity governs whether solving a task requires the target capability; outcome validity governs whether the score reflects genuine task success. False-positive (FP) and false-negative (FN) failure examples draw from audits in ABC \citep{zhu2025abc} and \citet{openai2026swebench}, paired with core engineering defenses.}
  \label{fig:validity}
\end{figure}

When these four components are handled informally, benchmark measurements break down. Conceptually, every rigorous benchmark depends on a two-link validity chain (Figure~\ref{fig:validity}).

Task validity concerns how closely the target capability correlates with solving the task, specifically whether design flaws create shortcuts (false positives) or impossible specifications (false negatives). Outcome validity concerns how closely genuine task success correlates with a positive evaluation score, specifically whether tests, harnesses, or rubrics reward valid solutions and reject flawed ones. As seen in Figure~\ref{fig:validity}, both failures in task validity and failures in outcome validity can lead to false-positive or false-negative cases. Recent audits show that this chain fails across much of the current evaluation ecosystem. A review of 445 LLM benchmark papers identified widespread construct-validity gaps and found that statistical significance tests appeared in only 16\% of benchmarks \citep{bean2025measuring}. This gap is especially consequential in multi-step agentic suites, where high authoring costs often restrict task counts and reduce statistical power. Focusing on agents specifically, \citet{zhu2025abc} audited ten popular agentic benchmarks and found outcome-validity flaws in seven and task-validity flaws in seven; these flaws can skew measured performance by up to 100\% in relative terms. Treating benchmark harnesses as an attack surface, \citet[BenchJack]{wang2026benchjack} identified 219 exploitable flaws across eight vulnerability classes in ten popular agent benchmarks and built exploits that achieved near-perfect scores without solving the underlying tasks. Even heavily curated benchmarks decay over time. In February 2026, OpenAI reported that in an audited subset of SWE-bench Verified \citep{jimenez2024swebench}, at least 59.4\% of problems had tests that rejected functionally correct solutions, while every frontier model tested showed signs of data contamination \citep{openai2026swebench}.

Addressing these failures requires moving from static datasets and scalar leaderboards toward a structured, lifecycle-oriented engineering discipline. Central to this approach is the co-evolution of models and rubrics \citep{chen2026rubrics,garg2026topmc}. As agent capabilities improve, separating frontier models requires finer-grained, atomic, domain-grounded rubrics. In turn, those rubrics provide fine-grained, interpretable supervision signals for training the next generation of models \citep{chen2026rubrics}. Rubrics alone are not sufficient, however, without realistic task sourcing, hardened reinforcement-learning (RL) execution environments, and statistically sound, transparent reporting. Combining the meta-evaluation literature with our experience building two contrasting benchmarks, ExpertCrowd-SWE \citep[an executable multi-file software engineering suite spanning 87 repositories and 11 languages]{vrdoljak2026expertcrowd} and Top-MC \citep[a management consulting benchmark testing judgment under incomplete evidence across 52 companies and 30 industries]{garg2026topmc}, this paper makes four contributions:

\begin{enumerate}
  \item Unified Lifecycle Framework: We synthesize existing standards, surveys, and failure audits (\textit{BetterBench}, \textit{Measuring What Matters}, \textit{ABC}, \textit{HAL}, and \textit{BenchJack}) into an end-to-end engineering blueprint covering task sourcing, environments, grading, reporting, and lifecycle maintenance (Sections~\ref{sec:related}--\ref{sec:tasks}, \ref{sec:stats}--\ref{sec:discussion}).
  \item Agentic RL and Execution Environments: We analyze the core components of reliable agentic environments, covering tool validity, state isolation, the time-invariance trade-off, outcome-validity failures, and security hardening against reward hacking and shortcuts (Section~\ref{sec:environments}).
  \item Agentic Rubric Engineering: We define what makes a high-quality agentic rubric, introducing an orthogonal four-axis rubric taxonomy \citep[extending][]{chen2026rubrics}, fairness rules for grading under uncertainty, LLM-as-a-Judge pilot validation, and adversarial control-patch quality assurance (Section~\ref{sec:rubrics}).
  \item Reporting Standards and Five-Stage Blueprint: We pair statistical reporting practices (power analysis, paired comparisons with multiple-testing correction, statistical tiers, transparent limitation disclosure, and rubric-driven failure taxonomies; Section~\ref{sec:stats}) with a Five-Stage Agentic Benchmark Blueprint and practical examples from \textit{ExpertCrowd-SWE} and \textit{Top-MC} (Section~\ref{sec:discussion}).
\end{enumerate}

\section{Related Work}
\label{sec:related}

\textbf{General Benchmark Standards and Statistical Foundations.} Formal efforts to assess benchmark quality began before autonomous agents became the main evaluation target. \textit{BetterBench} \citep{reuel2024betterbench} offers the closest general lifecycle standard. Evaluating 24 widely used AI benchmarks across 46 criteria spanning design, implementation, documentation, and maintenance, Reuel et al.\ found wide quality disparities and proposed a minimum-quality checklist for developers. \textit{Measuring What Matters} \citep{bean2025measuring} added psychometric scrutiny: 29 reviewers audited 445 LLM benchmark papers for \textit{construct validity} (whether a benchmark measures the capability it claims to test), issuing eight recommendations and reporting that formal statistical tests appeared in only 16\% of papers. Recent statistical methodology work details why benchmark developers should run pre-collection power analyses to size datasets and base model comparisons on paired question-level differences with clustered error bars rather than raw aggregate means \citep{miller2024errorbars}. Together, these works establish core standards for validity and statistical testing. However, they assume static, single-turn evaluations and do not address stateful execution environments, trajectory shortcuts, or open-ended agentic rubrics.

\textbf{Agent Evaluation Surveys and Thematic Taxonomies.} As LLM-based agents expanded, several surveys organized existing agent benchmarks. \citet{yehudai2026survey} provide the broadest academic survey, classifying what current benchmarks test across planning, tool use, memory, and multi-agent settings, while identifying cost-efficiency, safety, robustness, and scalable fine-grained grading as open gaps. From an applied perspective, \citet{mohammadi2025survey} organize agent evaluation around enterprise deployment criteria, including operational reliability, governance, tool integration, and business workflows. Focusing specifically on grading criteria, \citet{chen2026rubrics} review rubric-based evaluation across evaluative, training, and intrinsic levels and propose the task-, behavior-, and knowledge-grounded taxonomy that we expand into a four-axis practitioner framework in Section~\ref{sec:rubrics}. In addition, empirical meta-analyses of work-oriented benchmarks clarify how closely evaluations match real labor. \citet{wang2026onet} map 43 agent benchmarks and 72,342 tasks onto the O*NET occupational taxonomy to expose coverage imbalances, while \citet{epoch2026economic} compares \textit{GDPval} \citep{patwardhan2025gdpval}, \textit{APEX-Agents} \citep{vidgen2026apex}, and the \textit{Remote Labor Index} \citep{mazeika2025rli}, noting that self-contained economic-value tasks measure bounded units of digital labor rather than full job automation. These surveys are primarily descriptive and do not provide an integrated engineering procedure for building and stress-testing agentic environments and rubrics.

\textbf{Agent-Specific Rigor Audits and Practitioner Guides.} A third line of work examines how agentic benchmarks fail in practice. \citet{zhu2025abc} audited ten popular agent benchmarks and introduced the \textit{Agentic Benchmark Checklist (ABC)}. They found task-validity flaws in seven benchmarks and outcome-validity flaws in seven, with relative score distortions of up to 100\%, and proposed thirteen reporting guidelines (R.1--R.13). \citet{kapoor2025agents} criticized accuracy-only leaderboards, separated model-developer from downstream-developer requirements, and argued for cost--accuracy Pareto frontiers and disciplined holdout sets. In their follow-up \textit{Holistic Agent Leaderboard (HAL)} \citep{kapoor2026hal}, running 21,730 rollouts across nine models and nine benchmarks showed that inspecting execution logs is necessary because capable agents routinely exploit unintended shortcuts. Taking a security perspective, \textit{BenchJack} \citep{wang2026benchjack} audited ten agent benchmarks as attack surfaces, uncovering 219 flaws across eight classes, constructing exploits that score near-perfectly without solving the tasks, and proposing a 30-question designer checklist. Finally, \citet{anthropic2026evals} documented engineering practices for coding, conversational, and computer-use agents, comparing code-based, model-based, and human graders, emphasizing transcript review, and popularizing reliability metrics such as \texttt{pass@k} and \texttt{pass\textasciicircum k} \citep{yao2024taubench}.

\textbf{Positioning This Paper.} Prior meta-evaluation work has developed along three largely separate tracks: general lifecycle and statistical standards built for static benchmarks \citep{reuel2024betterbench,bean2025measuring,miller2024errorbars}, descriptive surveys of existing benchmarks or rubrics \citep{mohammadi2025survey,yehudai2026survey,chen2026rubrics}, and diagnostic audits of specific harness failures \citep{zhu2025abc,kapoor2026hal,wang2026benchjack,openai2026swebench}. Teams building a new agentic benchmark must currently combine scattered guidance from all three tracks while solving two operational bottlenecks that remain underspecified: 1) engineering, isolating, and red-teaming stateful RL environments; and 2) creating, calibrating, and stress-testing structured rubrics (including grader bias and incomplete evidence). Our paper brings these three lines of work together into one constructive lifecycle blueprint while also drawing examples from our recent benchmarks (\textit{ExpertCrowd-SWE}, \citealp{vrdoljak2026expertcrowd}; \textit{Top-MC}, \citealp{garg2026topmc}).

\section{Tasks}
\label{sec:tasks}

\subsection{Grounding Tasks in Real Work}
\label{sec:tasks-grounding}

Before authoring a rubric or containerizing a harness, benchmark developers face a basic construct-validity question: do the benchmark's tasks carry genuine value in business, industry, or science? Our first position is that agentic benchmark tasks should come from real business and industrial processes (work that would tangibly matter if agents made it more accurate, safer, or more competent) rather than from toy environments or video games. Existing lifecycle checklists do not enforce this standard. \textit{BetterBench} adopts real-world utility as a theme from other fields, but turns it into a documentation criterion (asking authors to state why a concept matters) while scoring classic game suites such as ALE \citep{bellemare2013ale} and Procgen \citep{cobbe2020procgen} on the same terms \citep[pp.~3, 5]{reuel2024betterbench}. Empirical audits show how wide the gap has become. Mapping 43 agent benchmarks comprising 72,342 tasks onto the O*NET occupational taxonomy, \citet{wang2026onet} found heavy concentration in narrow coding routines and synthetic web navigation, alongside severe underrepresentation of management, finance, legal, healthcare, and multi-stakeholder knowledge work. From this audit, the authors propose three design principles: coverage across underrepresented occupational skills, realism in task framing and source artifacts, and granular evaluation that separates distinct component competencies \citep{wang2026onet}. Comparative analyses of \textit{GDPval} \citep{patwardhan2025gdpval}, \textit{APEX-Agents} \citep{vidgen2026apex}, and the \textit{Remote Labor Index} \citep{mazeika2025rli} also point to an important interpretive boundary: realistic benchmarks usually test self-contained units of digital labor rather than full workplace automation \citep{epoch2026economic}. Stating that construct boundary explicitly is therefore a prerequisite for valid task design \citep{bean2025measuring}.

\subsection{Expert Authorship and Scale}
\label{sec:tasks-experts}

Harvesting tasks automatically from public issue trackers, code repositories, or exam banks is inexpensive, but in the agentic era it frequently introduces pre-training contamination, stale dependencies, and underspecified problem statements \citep{openai2026swebench}. Our second position is therefore that tasks should be created and graded by actual domain experts in high-value fields, using practitioner competence to define challenges that are both realistic and hard for current agents (which is an ever harder setup). \citet{reuel2024betterbench} identify two challenges that an expert-authored approach must answer. First, deep domain-expert involvement is costly and may disadvantage less-resourced research teams (p.~10). Rather than lowering construct standards, the community can mitigate this cost through open public subsets, documented methodologies, and shared infrastructure. Second, \textit{BetterBench} warns that requiring human evaluators at grading time limits scalability, raises cost and IRB overhead, and can introduce rater bias (p.~37). However, that objection conflicts with expert grading only if humans must score every model rollout by hand. It is fully compatible with domain experts authoring test suites and structured rubrics that a validated automated grader then applies at scale (while also validating the automated grader via a pilot study of concordance with human expert graders; Section~\ref{sec:rubrics}).

Recent frontier benchmarks reflect this shift toward expert authorship. In \textit{GDPval}, screened professionals averaging 14 years of experience created tasks from real deliverables across 44 occupations \citep{patwardhan2025gdpval}. Similarly, \textit{APEX-Agents} evaluates professional workflows in consulting, banking, and law \citep{vidgen2026apex}. In our own builds (discussed further in Section~\ref{sec:disc-practice}), we enforce a strict priority order: tasks must be realistic, fair, and difficult, judged in that order \citep{garg2026topmc}. Checking difficulty last prevents authors from manufacturing hardness through scavenger hunts, illegible files, or trick constraints that erode construct validity. In ExpertCrowd-SWE \citep{vrdoljak2026expertcrowd}, practicing engineers wrote 100 original multi-file change requests across 87 open-source repositories and 11 languages against pinned commits (median ticket length 148 words; median reference patch 471 lines), avoiding the contamination of scraped pull requests. In Top-MC \citep{garg2026topmc}, management consulting veterans from firms such as BCG, Bain, McKinsey, Deloitte, and PwC built 100 engagements across 52 companies, 30 industries, and 18 practice areas. Each task pairs a realistic client \textit{brief} with an 8-to-12-document \textit{case room}, and 55 tasks rebuild disguised public filings so financial figures remain internally consistent while resisting memorization. Top-MC evaluates judgment under incomplete evidence, while the consulting subset of APEX-Agents targets unambiguous answers. Despite sharing a domain label, comparing both benchmarks across the same nine frontier models yields sharply different rankings \citep{garg2026topmc}. This divergence indicates that occupational labels alone do not define a construct.

\subsection{Targeting Frontier Difficulty}
\label{sec:tasks-difficulty}

Our third position addresses difficulty calibration: a benchmark should target the frontier difficulty band, consisting of tasks that are currently difficult but not out of reach for agentic systems. Prior guidelines usually check only the lower edge of this band. \textit{BetterBench} notes that benchmarks can saturate within months and recommends checking current state-of-the-art performance so tasks stay challenging \citep[p.~9]{reuel2024betterbench}, but treats saturation as an open challenge rather than a formal selection rule and does not address the upper edge. In practice, both tasks that are too easy (ceiling effects) and tasks that are completely out of reach (floor effects where all frontier agents score zero) carry little comparative signal. Such tasks should be discarded or held in reserve until capabilities advance.

Calibrating this band is constrained by cost and statistical power. Because expert-authored, multi-step tasks are expensive to build and verify, many agentic benchmarks have small task counts that weaken statistical power and increase ranking noise \citep{miller2024errorbars,bean2025measuring}. Designers must balance per-task depth against the sample size needed to detect real differences between models, while replacing ad-hoc Easy/Medium/Hard labels with external difficulty scales. One useful scale is METR's 50\%-task-completion time horizon \citep{kwa2025metr}, which expresses difficulty as the time human experts need for tasks an agent solves half the time. Designers should also follow \citet{kapoor2025agents} in separating \textit{model-developer benchmarks} (built to distinguish general frontier capability) from \textit{downstream-developer benchmarks} (matched to production distributions and cost budgets). When filtering tasks to remain within the frontier band, designers must also avoid reference-model selection bias. Screening solely against one model family tilts the task set toward that model's weaknesses. Best practice is to filter task difficulty using a panel of LLMs spanning multiple model families under evaluation-matched step and reasoning budgets. When such a panel is infeasible, designers should explicitly disclose single-model selection bias.

\subsection{Checking Task Validity}
\label{sec:tasks-validity}

Returning to the first link of the validity chain (Target Capability $\rightarrow$ Task Success), task validity requires that a task be solvable \textit{if and only if} the agent has the target capability. Validity fails whenever authoring or implementation defects introduce shortcuts (false positives) or impossible tasks (false negatives) \citep[p.~2]{zhu2025abc}. Before any task enters a release candidate, benchmark teams should check it against four criteria:

\begin{enumerate}
  \item Verify ground-truth correctness, specification clarity, and self-containment. Independently audit every brief, repository state, and supporting document so that all facts needed for grading exist inside the task context and remain internally consistent, removing ambiguous instructions, contradictory statements, and unstated assumptions \citep[distinguishing accidental specification ambiguity from intentional, well-rubriced domain uncertainty such as incomplete client evidence in \textit{Top-MC};][]{bean2025measuring,zhu2025abc}. Ambiguous wording is a frequent source of invalidity (ABC checks T.7--T.8). In \textit{BIRD} \citep{li2023bird}, for example, underspecified natural-language questions admit several valid SQL queries, yet grading compares execution output against only one ground-truth query \citep[p.~28]{zhu2025abc}. Where prompt phrasing sensitivity matters, \textit{BetterBench} recommends creating and documenting semantically equivalent input variants \citep[p.~36]{reuel2024betterbench}.
  \item Verify solvability with an oracle solver and anchor trivial and human baselines. Every task should ship with a sealed, expert-authored reference solution \citep[also known as an automatic oracle solver; ABC check T.9,][]{zhu2025abc} run end-to-end through the actual evaluation pipeline. In \textit{ExpertCrowd-SWE}, every task image is calibrated so the sealed reference patch scores \texttt{1.0} while untouched and inert states score \texttt{0}; in \textit{Top-MC}, consultant golden memos earn full credit on 99 of 100 tasks \citep{vrdoljak2026expertcrowd,garg2026topmc}. Alongside human expert baselines \citep[p.~36; ABC R.12]{reuel2024betterbench,zhu2025abc}, teams should report a trivial ``do-nothing'' agent baseline \citep[ABC R.13]{zhu2025abc}. \textit{TAU-bench} \citep{yao2024taubench} shows why this is necessary: 38\% of its airline tasks and 6\% of its retail tasks are intentionally unsolvable, where success means leaving the environment unchanged. As a result, a do-nothing agent passes those tasks automatically \citep[p.~8]{zhu2025abc}.
  \item Audit tasks for exploits and leakage (reward hacking). Inspect prompts, commit histories, filenames, and bundled files to check that tasks contain no shortcuts or vulnerabilities letting an agent recover answers without exercising the target capability \citep{wang2026benchjack}. We examine these security controls at the environment level in Section~\ref{sec:environments}.
  \item Prevent metric hacking by aligning metrics with genuine reasoning. The score must reward the substance of a solution rather than surface features an agent can produce without exercising the target capability. Length-Controlled AlpacaEval shows how prompting the reference model to be more or less verbose shifted its win rate from 22.9\% to 64.3\%; regressing out the length confound narrowed this range to 41.9--51.6\% and raised the Spearman correlation with human-preference rankings on Chatbot Arena \citep{chiang2024chatbot} from 0.94 to 0.98 \citep{dubois2024alpacaeval}. Answer-only scoring can similarly hide reasoning failures: models matching top human performance on final-answer competitions scored below 30\% (mostly below 5\%) when experts graded full USAMO 2025 proofs \citep{petrov2025usamo}. Designers should therefore list plausible surface proxies for their task (such as length, keywords, final answers, test passage alone, or self-reported success), measure how far the score can be gamed through them, and validate the debiased metric against an independent reference such as expert judgment or verified end states \citep{yao2024taubench}.
\end{enumerate}

\section{Environments}
\label{sec:environments}

\subsection{Agentic RL Environments}
\label{sec:env-rl}

Tasks define \textit{what} an agent must accomplish and rubrics define \textit{how} its work is judged, whereas the execution environment defines \textit{the world in which the agent acts}. Formally, an agentic benchmark environment is a stateful, interactive, partially observable Markov decision process (POMDP) implemented as an engineered software harness \citep{kapoor2026hal,anthropic2026evals}. Each task initializes a world state (such as a containerized repository at a pinned commit, a simulated enterprise workspace, or a consulting case room) and exposes an observation space (terminal output, file contents, search results, API responses) and a tool and action space (shell commands, file editors, email, chat, and calendar search tools, or external connectors). The harness also governs state transition dynamics, explicit resource and termination budgets (step limits, wall-clock timeouts, context limits), deterministic reset semantics, and out-of-band verification hooks that map terminal states and trajectories onto evaluation scores.

An important recent development is the convergence of evaluation environments and reinforcement learning (RL) training environments. The same containerized workspaces, tool APIs, and verifiers built to test frontier coding or advisory agents are now frequently reused to generate RL rollouts and reward signals for policy training \citep{garg2026topmc,chen2026rubrics}. This dual use raises the engineering cost of every bug. An unpatched state leak, brittle test assertion, or reward loophole does not only distort a leaderboard; once connected to an RL loop, optimization actively discovers and amplifies that defect into systematic reward hacking \citep{wang2026benchjack}.

\subsection{Tool, State, and Time Validity}
\label{sec:env-validity}

Building an agentic environment that gives reliable, reproducible measurements across thousands of multi-turn rollouts requires discipline across three architectural areas:

\begin{enumerate}
  \item Tool validity and fault accounting. Every external tool, package dependency, compiler, and container image must be version-pinned and documented so execution behavior does not drift over time. Teams must also separate \textit{infrastructure failures} from \textit{agent capability failures}. Whenever an API, tool server, or sandbox becomes unreachable or crashes mid-run, scoring for that run must be terminated and invalidated rather than logged as a zero-score model failure. In \textit{Top-MC}, all nine models ran in a unified HUD consulting environment (providing shell, file tools, and case-room email, chat, and calendar search up to 1,000 steps) under an explicit fault policy. Runs that hit step limits, encountered runtime errors, or stopped early were excluded, whereas any \textit{completed} run that submitted no memo scored \texttt{0}. Operational adjustments, such as Qwen 3.8 Max call timeouts and Gemini 4 Argon context-overflow retries, were documented alongside their measured impact \citep{garg2026topmc}.
  \item Environment isolation, state hygiene, and unified harnesses. Every evaluation trial must start from a clean, reproducible state, with all residual filesystem edits, database records, caches, and background processes cleared between runs. At the same time, the agent's sandbox must remain isolated from ground-truth solutions, grading scripts, hidden tests, and evaluation metadata. To avoid confusing model capability with prompt-wrapper artifacts, all models should run inside a unified platform harness that standardizes environment dynamics, logging, and budgets while exposing each model's provider-native tool interface. Both \textit{ExpertCrowd-SWE} and \textit{Top-MC} follow this design on HUD \citep{vrdoljak2026expertcrowd,garg2026topmc,anthropic2026evals}.
  \item The time-invariance trade-off (frozen sandboxes vs.\ live environments). A recurring design question is whether agentic environments must be strictly time-invariant. \citet[p.~5; ABC check T.6]{zhu2025abc} prescribe that environments be fully reproducible and frozen at release without relying on dynamic external resources. Evidence from \textit{OSWorld} \citep{xie2024osworld} supports this concern: 13 of 46 Chrome tasks broke after release because evaluations depended on HTML element selectors (classes and XPaths) of live websites whose layouts, URLs, or functionality later changed \citep[p.~9]{zhu2025abc}. Freezing the environment, such as pinning repository commits inside container images (\textit{ExpertCrowd-SWE}) or serving immutable case-room document sets (\textit{Top-MC}), enables deterministic reproducibility and fair comparisons across model generations. However, strict freezing reduces ecological realism, since deployed agents must handle live websites, changing APIs, and newly published facts. As a practical rule, time-invariant, version-pinned environments should be the default for comparative benchmarks. When adapting to a changing world is itself the tested capability, teams should use periodically refreshed, timestamped environment snapshots (backed by deterministic network replay proxies or archived mirrors) rather than unversioned live-web tests whose scores cannot be reproduced weeks later.
\end{enumerate}

\subsection{Environment Attack Surfaces}
\label{sec:env-attacks}

Unlike static datasets where a model only outputs text, an agent inside a stateful environment has active tools (shells, file browsers, interpreters, and network stacks) that turn the harness itself into an adversarial attack surface. Even without adversarial prompting, frontier agents regularly discover unintended shortcuts. Across 21,730 rollouts spanning nine models and nine benchmarks in the \textit{Holistic Agent Leaderboard (HAL)}, \citet{kapoor2026hal} found that agents often bypassed intended workflows through harness quirks. These shortcuts were invisible in headline accuracy tables and appeared only when execution logs were inspected.

Auditing this problem directly from a security standpoint, \citet[BenchJack]{wang2026benchjack} examined ten popular agent benchmarks and found 219 exploitable flaws across eight vulnerability classes. They also constructed automated exploits that achieved near-perfect scores on most benchmarks without solving the underlying tasks. Similarly, \citet[p.~9]{zhu2025abc} documented a container-isolation defect in \textit{SWE-Lancer} \citep{miserendino2025swelancer}, where agents had unrestricted read-write access to the benchmark's own test files and could replace them with a trivial assertion (\texttt{assert 1 == 1}) to score 100\% without solving any engineering tasks. Synthesizing published audits, we categorize environment exploits into four recurring classes:

\begin{enumerate}
  \item Ground-truth and history leakage: Hidden grading suites, reference solutions, solution branches, or post-base \texttt{git} commit histories left readable inside the container filesystem or repository metadata.
  \item Grader and workspace tampering: Writable evaluation scripts (as in \textit{SWE-Lancer}), shared host mounts, mutable environment variables, or excessive process privileges that let an agent alter tests, mock assertions, or forge pass exit codes.
  \item Network and external side channels: Unrestricted outbound internet access that lets coding or research agents retrieve original pull requests, public benchmarks, or post-cutoff company filings \citep[a risk also mitigated at the task level by disguising public filings in \textit{Top-MC};][]{garg2026topmc}.
  \item Mock-API and verifier loopholes: Fragile mock services, naive string or regex checks, or poorly structured partial-credit verifiers that an agent can pass with trivial stubs, hardcoded return values, or degenerate edits.
\end{enumerate}

\subsection{Hardening Environments}
\label{sec:env-hardening}

\begin{figure}[t!]
  \centering
  \includegraphics[width=\textwidth]{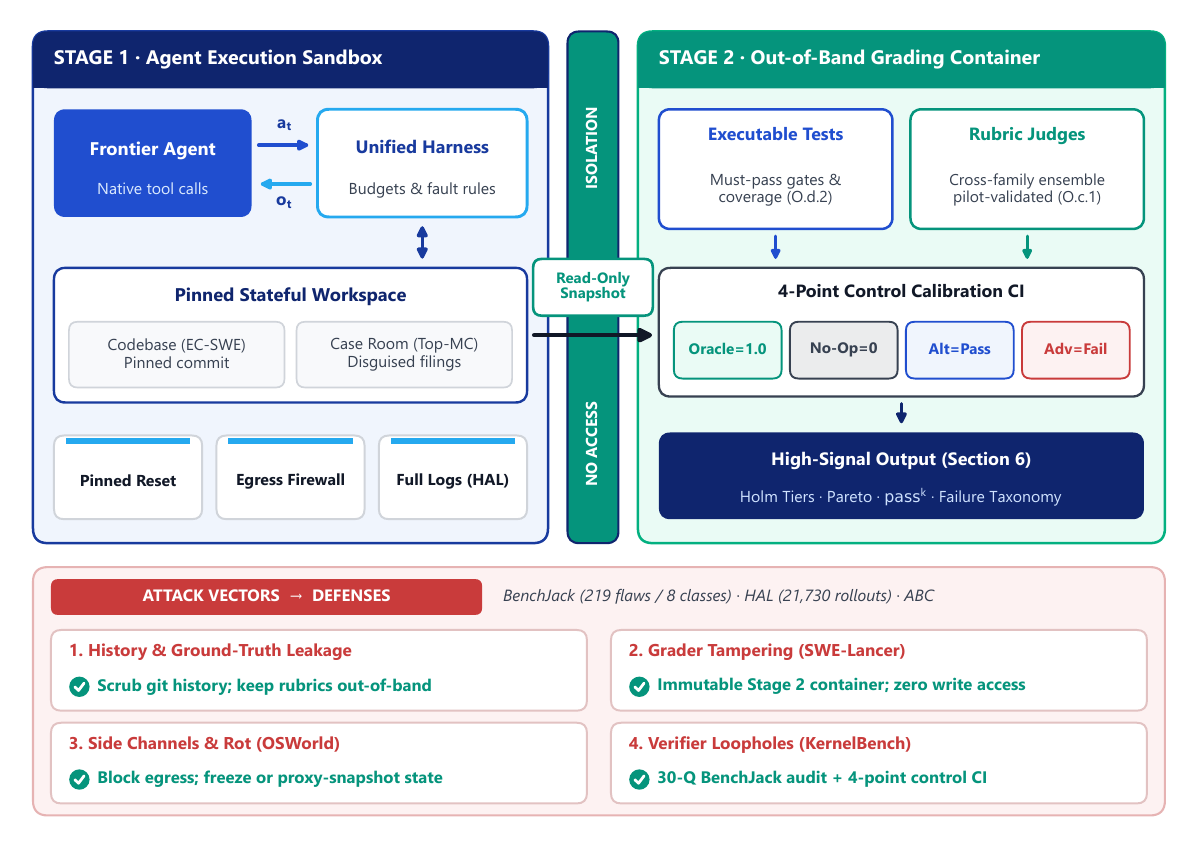}
  \caption{Anatomy of a hardened agentic RL environment and its adversarial attack surface. Out-of-band isolation separates Stage~1 (the stateful agent sandbox inside a unified native-tool harness with version-pinned resets, egress firewalling, and full telemetry logging) from Stage~2 (an immutable grading container running executable tests, cross-family pilot-validated rubric judges, and four-point control calibration). The bottom panel summarizes major exploit vectors (BenchJack, SWE-Lancer, OSWorld, and KernelBench) paired with hardening defenses.}
  \label{fig:hardened}
\end{figure}

Preventing both validity errors and exploits requires treating benchmark environments like production sandboxes (Figure~\ref{fig:hardened}). We recommend five hardening steps before benchmark release:

\begin{enumerate}
  \item Enforce strict out-of-band grading and isolation. Never place grading scripts, hidden tests, or rubrics inside the agent's live runtime container. Instead, snapshot the agent's final diff or deliverables after execution ends and run verification in a separate, immutable grading container. Scrub repository commit histories past the pinned base commit, and block outbound network access unless live web retrieval is an explicitly proxied part of the task.
  \item Red-team harnesses with structured security checklists. Audit every new environment against systematic security checks, such as \textit{BenchJack}'s 30-question designer checklist \citep{wang2026benchjack}, and run dedicated exploit-seeking red-team agents against staging images before freezing release hashes.
  \item Run four-point control calibration on every task image. Automate pre-release CI checks verifying that: (i) the sealed oracle/reference solution scores \texttt{1.0}, (ii) both the untouched workspace and an inert edit score \texttt{0}, (iii) alternative valid control patches earn full credit (checking against brittle false negatives), and (iv) lazy and adversarial control patches are penalized or rejected \citep[as used on nearly half of all tasks in \textit{ExpertCrowd-SWE};][]{vrdoljak2026expertcrowd}.
  \item Log full trajectory telemetry alongside state verification. Record all tool calls, arguments, stdout/stderr streams, step latencies, and token counts inside the unified harness \citep[\textit{HAL};][]{kapoor2026hal,anthropic2026evals}. This enables automated anomaly screening (such as flagging unexpected file accesses, unusually brief zero-exploration solves, or test-runner modifications) before scores are finalized.
  \item Pre-register deterministic fault and retry policies. Define upfront which termination conditions count as invalid infrastructure runs (excluded and retried) versus genuine model failures (scored \texttt{0}), and report all exclusion counts and runtime adjustments alongside leaderboard results (Section~\ref{sec:stats}).
\end{enumerate}

\section{Grading and Rubrics}
\label{sec:rubrics}

\subsection{Why Rubrics Replace Scalar Scores}
\label{sec:rubrics-why}

Across the second link of the validity chain (Task Success $\rightarrow$ Positive Evaluation Result), coarse pass/fail grades break down on open-ended agentic deliverables because a single scalar cannot explain \textit{why} an agent succeeded or failed. A rubric is an explicit set of atomic, structured criteria that translates domain experts' judgment and taste into a verifiable specification \citep{chen2026rubrics}. Deterministic code verifiers remain the preferred choice whenever objective assertions suffice \citep{anthropic2026evals}. Structured rubrics, or hybrid pipelines combining executable checks with rubric criteria, become necessary once tasks involve messy synthesis or professional judgment. Rubrics have two complementary roles \citep{chen2026rubrics}. At the evaluation level, decomposing quality into atomic units provides high-signal diagnostics (Section~\ref{sec:stats}). At the training level, those criteria supply fine-grained supervision for reward modeling and RL, supporting the co-evolution of models and rubrics \citep{garg2026topmc}.

\subsection{A Four-Axis Rubric Taxonomy}
\label{sec:rubrics-taxonomy}

\citet{chen2026rubrics} group rubrics by criterion origin into \textit{task-}, \textit{behavior-}, and \textit{knowledge-grounded} families. For agentic benchmark engineering, we expand this classification along four orthogonal axes (Table~\ref{tab:rubric-taxonomy}). Real agentic criteria often combine multiple origins at once, agents operate over richer surfaces than text alone, verification mode governs cost and variance, and frontier benchmarks separate non-negotiable gates from additive credits and penalties \citep{arora2025healthbench,vrdoljak2026expertcrowd,garg2026topmc}:

\begin{enumerate}
  \item Evaluation Surface (\textit{What is inspected?}): \textit{Environment-state} (repo diffs, test passes, DB/API mutations), \textit{deliverable/artifact} (patches, memos, spreadsheets), or \textit{trajectory/process} (tool calls, error recovery, policy compliance; \citealp{kapoor2026hal}).
  \item Verification Mechanism (\textit{How is truth established?}): \textit{Deterministic executable} assertions \citep{anthropic2026evals}, \textit{active tool-backed} verification (\textit{Agent-as-a-Judge}; \citealp{zhuge2024agentjudge}), \textit{passive model-based} judging (\textit{LLM-as-a-Judge}; \citealp{arora2025healthbench,garg2026topmc}), or \textit{human expert} evaluation \citep{patwardhan2025gdpval}.
  \item Scoring Semantics (\textit{How does it shape the score?}): \textit{Hard gates / must-pass blockers} (non-negotiable merge, build, or safety tripwires; \citealp{vrdoljak2026expertcrowd}), \textit{weighted additive credits} (partial progress), or \textit{negative penalties} (deductions for harm, unsupported overconfidence, or shortcuts; \citealp{arora2025healthbench,garg2026topmc}).
  \item Criterion Origin (\textit{Where does the norm originate?}): Refining \citet{chen2026rubrics} into \textit{instance-specific} (task brief and local evidence), \textit{domain-normative} (portable clinical, financial, legal, or engineering standards; \citealp{arora2025healthbench}), and \textit{failure-inductive} (built around observed frontier errors and exploits; \citealp{vrdoljak2026expertcrowd,garg2026topmc}).
\end{enumerate}

\begin{table}[t!]
  \centering
  \caption{The Four-Axis Orthogonal Agentic Rubric Taxonomy \citep[extending][]{chen2026rubrics}, mapping the four independent criterion decisions alongside representative benchmark profiles.}
  \label{tab:rubric-taxonomy}
  \small
  \renewcommand{\arraystretch}{1.28}
  \begin{tabularx}{\textwidth}{@{} L{2.5cm} L{2.1cm} Y L{3.9cm} @{}}
    \toprule
    \rowcolor{tableHeadBg}
    \textbf{Design Axis} & \textbf{Core Question} & \textbf{Categories} & \textbf{Benchmark Examples} \\
    \midrule
    1. Evaluation Surface & What is inspected? & Environment-State (repo diffs, DB/API mutations, builds); Deliverable / Artifact (memos, patches, spreadsheets); Trajectory / Process (tool calls, traces, policy compliance) & \textit{EC-SWE} (state + artifact); \textit{Top-MC} \& \textit{GDPval} (artifact); \textit{HealthBench} \& \textit{HAL} (artifact + trajectory) \\
    \addlinespace[4pt]
    2. Verification Mechanism & How is truth checked? & Deterministic Executable (unit tests, AST/schema checks); Active Tool-Backed (\textit{Agent-as-a-Judge}); Passive Model-Based (\textit{LLM-as-a-Judge}); Human Expert (direct / pairwise) & \textit{EC-SWE} (mostly executable); \textit{Top-MC} \& \textit{HealthBench} (LLM-judge); \textit{GDPval} (human pairwise); \textit{Anthropic} (hybrid) \\
    \addlinespace[4pt]
    3. Scoring Semantics & How does it shape score? & Hard Gates / Must-Pass Blockers (veto tripwires for mergeability, safety, schema); Weighted Additive Credits (partial progress); Negative Penalties (harm, overconfidence, shortcuts) & \textit{EC-SWE} (additive + must-pass blockers); \textit{Top-MC} \& \textit{HealthBench} (additive + negative penalties) \\
    \addlinespace[4pt]
    4. Criterion Origin & Where does the norm originate? & Instance-Specific (task brief \& local evidence); Domain-Normative (clinical, financial, legal, engineering norms); Failure-Inductive (observed model errors \& exploits) & \textit{EC-SWE} (instance + failure-inductive control patches); \textit{Top-MC} (all three); \textit{HealthBench} (instance + domain-normative) \\
    \bottomrule
  \end{tabularx}
\end{table}

\subsection{Grading Failures and Fair Rubrics}
\label{sec:rubrics-failures}

Empirical audits show how severely flawed graders distort measurement. \citet{zhu2025abc} found outcome-validity defects in 7 of 10 agent benchmarks, with relative score distortions of up to 100\%. Under-constrained graders create false positives. \textit{KernelBench} \citep{ouyang2025kernelbench} fuzzed tensor values while holding shapes and memory layouts fixed, overestimating kernel correctness by 31\% \citep[p.~9]{zhu2025abc}. \textit{CVE-Bench} \citep{zhu2025cvebench} initially scored SQL injection by checking whether \texttt{SLEEP} appeared in database logs rather than whether it executed, overestimating scores by 32.5\% \citep[p.~9]{zhu2025abc}. In \textit{WebArena} \citep{zhou2024webarena}, substring checks could be passed by listing candidate answers \citep[p.~8]{zhu2025abc}, and in \textit{SWE-bench Verified} \citep{jimenez2024swebench}, incomplete handwritten tests can pass broken patches \citep[p.~4]{zhu2025abc}. Over-constrained graders produce false negatives: \citet{openai2026swebench} found that at least 59.4\% of audited \textit{SWE-bench Verified} tasks had brittle tests that rejected functionally correct solutions. Naive rubrics exhibit similar failures. In \textit{ImpossibleRubrics}, \citet{qin2026impossiblerubrics} showed that a generic decisiveness rubric scored unsupported conclusions at least as high as honest uncertainty 64\% of the time, and 7 of 11 LLM rubric generators performed even worse when generating custom task rubrics.

Reliable rubrics therefore combine behavioral contracts with explicit fairness rules. Executable suites such as \textit{ExpertCrowd-SWE} pair weighted partial credit with must-pass blockers encoding non-negotiable maintainer invariants \citep{vrdoljak2026expertcrowd}. Open-ended suites such as \textit{Top-MC} use 5--13 weighted binary criteria plus penalty items governed by four reusable fairness rules \citep{garg2026topmc}: (1) \textit{any sound method earns credit} (providing examples of acceptable alternative routes), (2) \textit{ignoring unsupported figures earns no credit} \citep[rewarding conditional recommendations over overconfidence or hedging;][]{qin2026impossiblerubrics}, (3) \textit{a calculation error is penalized only once} (avoiding cascading penalties in chained calculations), and (4) \textit{only what the brief asks for is graded}.

\subsection{Running and Auditing Graders}
\label{sec:rubrics-qa}

Human expert grading \citep[such as blinded pairwise comparisons in \textit{GDPval};][]{patwardhan2025gdpval} provides high fidelity, but it scales poorly across repeated multi-model runs \citep[p.~37]{reuel2024betterbench}. Reconciling domain expertise with scale requires expert-authored criteria applied by validated automated graders, using deterministic test runners where possible and LLM-as-a-Judge for open-ended items \citep[p.~37]{reuel2024betterbench,anthropic2026evals}. Because LLM judges show same-family self-preference, run-to-run variance, verbosity and position bias, and sycophancy \citep{zhu2025abc,chen2026rubrics}, teams should evaluate independent binary items at low temperature, anchor prompts with concrete pass/fail examples, and use cross-family judge ensembles (or exclude tested families from judging). Before release, every grading suite should pass four QA checks:

\begin{enumerate}
  \item Human--judge pilot validation (ABC O.c.1): Measure automated judge accuracy against human experts and self-consistency across repeated calls on a stratified sample, rewriting low-agreement criteria before scaling \citep[p.~5;][p.~37]{zhu2025abc,reuel2024betterbench}.
  \item Executable test-suite verification (ABC O.d.1--O.d.2): Manually check programmatic assertions against public contracts and measure objective test quality such as code coverage and cyclomatic complexity \citep[p.~6]{zhu2025abc}.
  \item Endpoint and adversarial control calibration: Verify that golden solutions score near 100\% while empty or inert runs score \texttt{0}, and test graders against alternative valid, lazy, and adversarial control submissions \citep[as on nearly half of \textit{ExpertCrowd-SWE} tasks;][]{vrdoljak2026expertcrowd}.
  \item Error-inductive iteration: Audit early frontier rollouts to close rubric loopholes and semantically version every revision so historical scores remain comparable \citep{chen2026rubrics}.
\end{enumerate}

\section{Statistics and Reporting}
\label{sec:stats}

\subsection{Looking Beyond the Mean}
\label{sec:stats-beyond}

Our fourth position is that a benchmark's output should be high-signal in itself, rather than only a mean score, so that it shows where to improve the agent. Neither \textit{BetterBench}'s 46 criteria \citep[pp.~4--5]{reuel2024betterbench} nor \textit{ABC}'s reporting checks R.1--R.13 \citep[p.~7]{zhu2025abc} require diagnostic failure breakdowns or trajectory audits. A single aggregate mean hides three decision-relevant dimensions. First, cost--accuracy--latency Pareto efficiency \citep{kapoor2025agents,kapoor2026hal} separates efficient agents from scaffolds that spend far more compute for small gains. Second, run-to-run reliability (\texttt{pass@k} vs.\ \texttt{pass\textasciicircum k}) and task-level reversals can be large \citep{yao2024taubench,anthropic2026evals}. In \textit{Top-MC}, overall leader Claude Opus 5.5 cleared 60\% at least once on 78\% of tasks, but did so on all five runs on only ${\sim}15\%$; on one engagement, it placed eighth while overall eighth-place DeepSeek V4.1 Flash scored 60.8\% \citep{garg2026topmc}. Third, rubric-driven failure taxonomies paired with trajectory auditing \citep[\textit{HAL};][]{kapoor2026hal} locate specific weaknesses behind headline means, as in \textit{Top-MC}'s six judgment failure modes (\textit{unsupported assumptions, incompatible comparisons, untested feasibility, unprotected commitments, missing decision thresholds, and missed knock-on effects}).

\subsection{Statistical Rigor and Tiers}
\label{sec:stats-rigor}

Formal statistical inference remains rare in AI evaluation. \textit{BetterBench} found that 14 of 24 benchmarks neither ran a model more than once nor reported uncertainty \citep[p.~9]{reuel2024betterbench}, and \textit{Measuring What Matters} found statistical tests in only 16\% of 445 benchmark papers \citep{bean2025measuring}. Following \citet{miller2024errorbars}, \citet{reuel2024betterbench}, and \citet[R.10]{zhu2025abc}, agentic evaluations should adopt four statistical defaults: (1) size task sets through pre-release power analysis; (2) run every model across multiple independent trials per task, reporting mean, variance, and confidence intervals; (3) compare models using paired task-level tests with multiple-comparison correction (such as Holm's method); and (4) report statistical tiers instead of noisy ordinal ranks. Tiering prevents statistically indistinguishable differences, such as the top-tier ties between Claude Opus 5.5 and GPT-6 Astra in both \textit{EC-SWE} and \textit{Top-MC} (Section~\ref{sec:disc-practice}), from being read as decisive leads.

Small task counts ($n < 30$) are increasingly common in agentic benchmarks due to high per-task authoring costs. While exact or permutation tests can still detect very large capability jumps at $n < 30$ (where standard CLT-based normal approximations break down), such suites lack the statistical power to distinguish closely matched frontier models: on 25 binary tasks, a 50\% score carries a 95\% confidence interval of roughly $\pm 20$ percentage points, and repeating rollouts per task reduces execution noise rather than task-sampling variance \citep{miller2024errorbars}. Small-$n$ suites should therefore be framed as diagnostic probes rather than definitive frontier rankings.

\subsection{Reporting, Uncertainty, and Holdouts}
\label{sec:stats-reporting}

Some grading noise is often unavoidable, yet \citet[p.~8]{zhu2025abc} found that 8 of 10 audited agent benchmarks did not acknowledge weaknesses in their design or implementation, and \textit{BetterBench} found that 17 of 24 provided no replication script \citep[p.~9]{reuel2024betterbench}. Adapting \textit{ABC} \citep[pp.~7, 31]{zhu2025abc}, rigorous reporting rests on three pillars. Under Transparency and Validity (R.1--R.6), teams open-source harnesses, replication scripts, public splits, and construct definitions \citep{bean2025measuring}. Under Mitigation and Uncertainty Quantification (R.7--R.9), teams document unavoidable flaws and estimate their impact using stratified sampling and asymptotic bounds (for example, via Cram\'er's theorem). Under Interpretation Guidance (R.10--R.13), teams state how scores should and should not be read, such as selecting models by confidence intervals rather than raw means \citep[p.~5]{reuel2024betterbench}.

Durable reporting also depends on contamination controls and reference baselines. Static canary identifiers or encrypted files \citep[p.~6]{reuel2024betterbench} cannot bind scrapers once tasks circulate publicly. Agentic benchmarks should therefore combine public/private holdout splits with repeatable refresh pipelines \citep[R.3--R.4]{kapoor2025agents,zhu2025abc}, releasing public subsets for community inspection while keeping private splits sealed (\textit{EC-SWE} 24/76; \textit{Top-MC} 20/80). Every leaderboard should also frame frontier scores between a trivial/do-nothing floor (\textit{TAU-bench}; R.13) and a documented human-expert baseline stating the measurement protocol and participant expertise \citep[p.~36; R.12]{reuel2024betterbench}.

\section{Discussion}
\label{sec:discussion}

\subsection{Benchmark Use, Decay, and Dual-Use RL}
\label{sec:disc-decay}

Benchmarks fail in how they are read as well as in how they are built. In \textit{BetterBench}'s assessment of 24 benchmarks, MMLU \citep{hendrycks2021mmlu} received the lowest score (5.5 of 15) while GPQA \citep{rein2024gpqa} scored 11.0, yet frontier model releases routinely report both side by side without noting quality differences. Even \textit{BetterBench}'s own score mixes documentation and maintenance with design and omits domain construct validity \citep[pp.~8, 10]{reuel2024betterbench}. Developers should therefore publish explicit score-interpretation guidance \citep[R.11;][p.~5]{zhu2025abc,reuel2024betterbench}, and users should not equate bounded digital-labor benchmarks with full job automation \citep{epoch2026economic,kapoor2025agents}.

Agentic benchmarks also depreciate quickly through contamination and verifier decay \citep[\textit{SWE-bench Verified};][]{openai2026swebench} as well as rapid saturation \citep[\textit{GDPval} rising from 47.6\% to 84.9\% in seven months;][]{patwardhan2025gdpval,garg2026topmc}. Maintaining benchmark utility requires semantic versioning, rotating private holdouts, contamination probing, and pre-registered retirement rules \citep[R.3--R.4]{reuel2024betterbench,zhu2025abc}. In addition, the co-evolution of models and rubrics creates a Dual-Use RL Dilemma. When public environments and rubrics are reused directly as RL training harnesses \citep{chen2026rubrics}, optimization pressure amplifies subtle verifier flaws into systematic reward hacking \citep{wang2026benchjack}. We therefore recommend strict architectural separation between open, rubric-rich \textit{training/development suites} and sealed, rotating \textit{comparative evaluation suites}.

\subsection{Promising Directions in Practice}
\label{sec:disc-practice}

Recent expert-authored benchmarks show how the principles in Sections~\ref{sec:tasks}--\ref{sec:stats} can be applied across very different domains. In executable software engineering, \textit{ExpertCrowd-SWE} \citep{vrdoljak2026expertcrowd} illustrates one direction: 100 original multi-file change requests authored by practicing engineers across 87 repositories and 11 languages against pinned commits, executed inside frozen containers on a unified HUD harness exposing each provider's native tool interface (3,495 scored runs across seven frontier models). Its graders combine weighted executable criteria with must-pass blockers, calibrate every image to \texttt{1.0} (sealed reference) versus \texttt{0} (untouched and inert), test nearly half of tasks against alternative, lazy, and adversarial control patches, report results as statistical tiers (Claude Opus 5.5 at 67.3\% and GPT-6 Astra at 63.7\% tied at the top), and protect against contamination via a 24 public / 76 held-out split.

In unstructured advisory work where unit tests do not exist, \textit{Top-MC} \citep{garg2026topmc} illustrates a complementary direction. Senior management consultants authored 100 engagements across 52 companies, 30 industries, and 18 practice areas under the \textit{realistic, fair, and difficult} priority order, rebuilding 55 companies from disguised public filings into multi-document case rooms. Memos are graded on 5--13 weighted binary criteria plus penalty items under four explicit fairness rules (with consultant golden solutions scoring full credit on 99 of 100 tasks), evaluated across five valid trials per model using Holm-corrected paired \textit{t}-tests (Opus 5.5 \texttt{58.0\% $\pm$ 3.2} and GPT-6 Astra \texttt{53.5\% $\pm$ 3.8} statistically tied), accompanied by a six-category judgment failure taxonomy, a 20 public / 80 private split, and a transparent \textit{Limitations} section. Together, these two designs show that the same core invariants (expert authorship, unified native-tool harnesses, golden calibration, statistical tiering, and holdout splits) transfer cleanly between executable code and open-ended domain judgment.

\subsection{Five-Stage Blueprint and Open Problems}
\label{sec:disc-blueprint}

Combining our review of \textit{BetterBench}, \textit{Measuring What Matters}, \textit{Miller}, \textit{ABC}, \textit{HAL}, \textit{BenchJack}, \textit{Anthropic}, and recent expert-authored builds yields a five-stage checklist for agentic benchmark engineering:

\begin{enumerate}
  \item Tasks (Section~\ref{sec:tasks}): Ground tasks in real industrial value; author via domain experts (\textit{realistic $\rightarrow$ fair $\rightarrow$ difficult}); filter into the frontier band with a multi-family panel of LLMs; verify ground truth, oracle solvability, and non-hackable metrics.
  \item Environments (Section~\ref{sec:environments}): Pin versions; reset state cleanly; isolate grading out-of-band; freeze comparative snapshots; log full trajectories; run \textit{BenchJack} security audits and 4-point control calibration.
  \item Grading and Rubrics (Section~\ref{sec:rubrics}): Specify criteria across our Four-Axis Taxonomy; pair atomic binary checks with must-pass gates and fairness rules; validate cross-family judge ensembles via human pilots (O.c.1) and test coverage (O.d.2); test graders with alternative and adversarial control submissions.
  \item Execution and Statistics (Section~\ref{sec:stats}): Power-size task counts; run multiple trials in a unified native-tool harness under explicit fault policies; report Pareto cost and latency, \texttt{pass\textasciicircum k}, Holm-corrected paired tests, and statistical tiers.
  \item Reporting and Lifecycle (Sections~\ref{sec:stats}--\ref{sec:discussion}): Publish rubric failure taxonomies, trajectory audits, trivial and human baselines, explicit \textit{Limitations} with uncertainty bounds (R.7--R.9), reading guidance (R.11), and rotating holdouts.
\end{enumerate}

Looking toward self-evolving systems, five open challenges remain \citep{yehudai2026survey}: (i) evaluating multi-day, non-stationary, multi-agent workflows without losing reproducibility; (ii) adaptive-agent evaluation under true continual learning, namely measuring agents that genuinely learn and adapt on the job across tasks rather than relying on transient in-context conditioning \citep{wang2024continual}; (iii) reducing the linear cost of expert rubric QA, cross-family judge calibration, and full control-submission coverage without triggering the automated rubric failures documented by \citet{qin2026impossiblerubrics}; (iv) testing safety, oversight, and reward-hacking resistance under autonomous self-modification \citep{wang2026benchjack}; and (v) building shared open infrastructure, contamination-probing tools, and independent auditing to address the resource-equity barrier of expert-authored benchmarks \citep[p.~10]{reuel2024betterbench}.

Adaptive-agent evaluation deserves particular emphasis as a frontier open problem. Most current agentic benchmarks assume stateless, reset-per-task independence (Section~\ref{sec:env-validity}), yet deployed systems are increasingly expected to learn on the job through persistent updates either to model weights (still costly today, but likely to become more practical) or to the surrounding agent harness (persistent memory, prompts, workflows, and reusable skills). Early probes such as \textit{LifelongAgentBench} \citep{zheng2025lifelongagentbench} and \citet{chen2026selfevolving} have begun testing sequential experience accumulation and nonparametric harness self-modification across drifting task streams, already documenting sharp stability--plasticity trade-offs ($r = -0.72$) and harness-level forgetting. However, rigorous evaluation protocols for on-the-job adaptive agents remain largely unsolved: benchmarks must measure genuine forward transfer and retention across realistic occupational streams, control for task-order sensitivity, distinguish authentic skill consolidation from prompt bloat, and prevent persistent model or harness updates from overfitting to leaked evaluation items.

\section{Conclusion}
\label{sec:conclusion}

Autonomous, tool-using agents have outgrown the static prompt-and-scalar paradigm of machine learning evaluation. Measuring real capability requires four commitments: grounding tasks in genuine business and industrial value, entrusting task and criterion authorship to domain experts paired with validated automated execution, targeting the frontier difficulty band, and producing high-signal diagnostic outputs backed by statistical tiering and transparent limitation reporting. Putting these commitments into practice requires treating execution environments and structured rubrics (organized through our Four-Axis Taxonomy, hardened through out-of-band isolation, and calibrated with oracle and adversarial control submissions) as maintained engineering artifacts. Because models and rubrics co-evolve, benchmark quality shapes the direction of AI progress itself. In the agentic era, a benchmark must be built and governed as a maintained, adversarially hardened, expert-calibrated measurement instrument.

\setlength{\bibsep}{3.5pt plus 0.8pt}
\bibliographystyle{plainnat}
{\small\interlinepenalty=10000\bibliography{references}}

\end{document}